\documentclass[a4paper,twoside]{article}
\usepackage{graphicx}
\usepackage{amssymb}
\usepackage{amsmath}
\usepackage[T1]{fontenc}
\usepackage{pslatex}
\usepackage{algorithm2e}
\usepackage{apalike}
\usepackage{url}
\usepackage{placeins}
\usepackage[bottom]{footmisc}
\usepackage{SCITEPRESS}

\begin{document}
\title{Guará 0.8B: A Small Language Model for Brazilian Contexts}

\author{\authorname{Wandemberg Gibaut\sup{1}} and \authorname{Pedro Augusto Luiz\sup{1}}
\affiliation{\sup{1}Eldorado Research Institute, Campinas, Brazil}
}

\abstract{We present Guará 0.8B, a small language model for Brazilian contexts obtained through continued pretraining and instruction tuning of Qwen3.5 0.8B Base. Its recipe combines a configured 50-million-token Aurora-PT adaptation stage with one billion serialized instruction tokens, balancing general assistance, reasoning, code, tool-oriented interaction, retrieval, structured output, and Brazilian examination contexts. The resulting text model contains 752 million parameters. We compare it with five compact instruction models using nine Portuguese-harness tasks and 44 tasks from a modified PoETa V2 execution, auditing 318 model--task artifacts. Guará achieves the highest observed ENEM and OAB accuracy and HateBR macro-F1 in the Portuguese harness among these comparators; documented examination-source overlap prevents interpreting the ENEM and OAB results as evidence of generalization to unseen questions. Modified-PoETa results extend the profile to code descriptions, reasoning, and proverbs. We document completed task coverage, dataset substitutions, output-scoring sensitivity, and corrected similarity scoring rather than treating the execution as an official leaderboard result. All six models use the modified PoETa protocol. The study presents a reproducible compact-model recipe and a task-dependent evaluation profile; documented examination-source overlap, absent ablations, and protocol differences limit causal and generalization claims.}
\onecolumn \maketitle \normalsize \setcounter{footnote}{0} \vfill

\section{\uppercase{Introduction}}
\noindent A useful language model for Brazilian contexts must do more than produce grammatical Portuguese. It should interpret locally familiar educational and institutional language, recognize regional expressions and cultural differences, follow instructions in Brazilian Portuguese, and support practical interaction formats such as structured responses and grounded question answering. Addressing this combination with a compact model is attractive when model storage, training resources, and deployment infrastructure are constrained. Compactness alone, however, does not establish either cultural competence or deployment efficiency; both require direct evaluation.

\begin{figure*}[!t]
\centering\includegraphics[width=.98\textwidth]{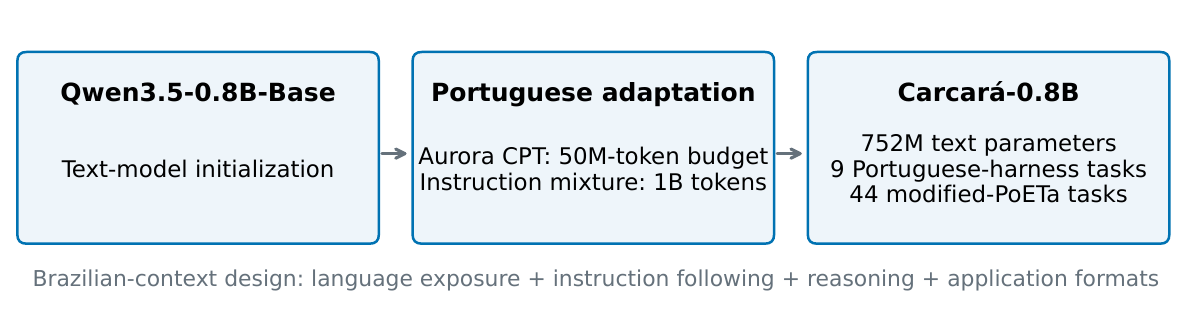}
\caption{Guará 0.8B development and evaluation. The 50M CPT allocation is documented in the supplied configuration; the completed instruction checkpoint records 1B serialized tokens. The final model is evaluated against instruction-tuned peers.}
\label{fig:overview}
\end{figure*}

We present Guará 0.8B, a small language model developed by continuing the pretraining (CPT) of Qwen3.5 0.8B Base \cite{qwen35} and subsequently instruction tuning it on a Portuguese data mixture. The central design is to reuse a multilingual initialization while allocating additional training to Portuguese exposure and task-diverse instruction following. Guará 0.8B retains the inherited text-model architecture and contains approximately 752 million parameters. Figure~\ref{fig:overview} summarizes the development path.

The model is intended as a compact research platform for Brazilian-context assistance. We operationalize this objective through Portuguese continued pretraining, Brazilian Portuguese instructions, and a mixture that includes local examination-style reasoning alongside general and application-oriented tasks. We do not equate this design intent with comprehensive validation of Brazilian culture, regional variation, or professional expertise.

This paper contributes a model-development recipe with an explicit data-allocation rationale and an evaluation across two Portuguese benchmark implementations against five instruction-tuned peers. The comparison is restricted to Qwen 3.5 0.8B (Instruct version), Qwen 2.5 0.5B Instruct, Qwen 2.5 1.5B Instruct, SmolLM 2 1.7B Instruct, and Tucano 1b1 Instruct \cite{qwen35,qwen25,smollm2,tucano}. We use the released checkpoint names: Qwen 3.5 0.8B denotes the post-trained comparator, whereas Qwen3.5 0.8B Base denotes the initialization; Tucano's ``1b1 denotes its nominal 1.1-billion-parameter size. We report task-specific outcomes from nine Portuguese-harness tasks and 44 modified-PoETa tasks \cite{garcia,poeta}. The analysis describes the final Guará 0.8B checkpoint; it does not isolate the causal contribution of individual training stages or mixture components.

The remainder of this paper reviews related models and datasets in Section~\ref{sec:related}, describes development in Section~\ref{sec:development}, and presents the evaluation protocol in Section~\ref{sec:evaluation}. Results and discussion follow in Sections~\ref{sec:results} and~\ref{sec:discussion}; Section~\ref{sec:future} outlines future work before the conclusion.

\section{\uppercase{Related Work}}\label{sec:related}
\subsection{Portuguese Language Models}
\noindent Portuguese-specific language modeling has advanced through both dedicated pretraining and adaptation of multilingual models. Tucano introduced Portuguese text-generation models and GigaVerbo, establishing an openly documented route for Portuguese model development \cite{tucano}. Tucano~2 extends this direction with additional pretraining resources, instruction data, and broader evaluation \cite{tucano2}. The chronological survey of Brazilian Portuguese models \cite{amadeussurvey} places these efforts in the broader development of Brazilian Portuguese language models. Gervásio PT* adapts Llama~2 through Portuguese instruction data \cite{gervasio}.

\subsection{Portuguese Datasets and Evaluation}
Aurora-PT supplies Portuguese text spanning Brazilian and European varieties \cite{aurora}, while GigaVerbo-v2-SFT organizes instruction data into distinct categories \cite{gigaverbosft}. Complementary reasoning resources include synthetic prompt--thought--answer examples and the Bode-reasoning dataset, which incorporates Brazilian examination material \cite{reasoningpt,bode}.

The Open Portuguese LLM Leaderboard harness covers examination, semantic, and social-text tasks \cite{garcia}. PoETa V2 extends evaluation to translated reasoning, knowledge, question-answering, and proverb tasks \cite{poeta}. We use both implementations to characterize the same model, but do not treat similarly named tasks as interchangeable. Their data selections, demonstrations, and answer extraction differ. Code-line description supplies a limited code-related probe; neither suite directly validates executable tool use, program correctness, or retrieval faithfulness.

Our contribution combines these resources under a compact-model budget, with explicit token allocations and evaluation across both implementations.

\section{\uppercase{Guará 0.8B Development}}\label{sec:development}
\subsection{Initialization and Model Scope}
\noindent Guará 0.8B initializes from \texttt{Qwen3.5 0.8B Base}, with revision recorded in the supplied experiment configuration. The implementation loads the text model and retains its tokenizer and architectural structure. The label ``0.8B'' follows the parent model's nominal size; the runtime text-model parameter count is approximately 0.752B. The work concerns text-based assistance and evaluation, not visual-language capability.

The development path separates continued pretraining from instruction tuning. Continued pretraining increases exposure to Portuguese text without imposing a dialogue structure on the entire corpus. Instruction tuning then optimizes the model for responding to requests in Brazilian Portuguese. This separation allows ordinary documents to support language adaptation while reserving dialogue supervision for instruction following. It also permits each stage to use its own learning rate and data budget. These are methodological motivations, not demonstrated performance gains. This separation makes the intended roles of the data sources explicit, although the present final-checkpoint comparison is not a stage ablation.

The execution target was a single L40S GPU; the hardware evidence and training-memory considerations are detailed below. We therefore use small model size as a design constraint rather than claiming measured latency, energy, or total-memory superiority. The recorded parameter count alone is insufficient to determine end-to-end deployment cost.

\subsection{Portuguese Continued Pretraining}
\noindent The supplied Aurora-slice configuration specifies 50 million CPT tokens from one shard of Aurora-PT, with the dataset revision pinned. Aurora-PT is selected to supply broad Portuguese language exposure before instruction tuning. Brazilian specificity is therefore not assumed to come exclusively from this corpus. It is reinforced through the later instruction mixture and Portuguese system instructions.

The configuration selects a single Parquet shard and streams it in small batches, limiting the need to hold the corpus in memory. Documents exceeding the configured character bound are excluded, and the tokenizer used for the model determines token accounting. The 50M allocation is a bounded language-adaptation experiment, not a claim to have sampled the full distribution of Aurora-PT. In particular, using one shard does not establish balance across Brazilian regions, dialects, genres, or demographics. The configured sequence length is 1,024.


\subsection{Why a Mixed Instruction Dataset?}
\noindent The central data-design choice is to allocate the instruction budget across complementary capabilities instead of training only on conversation or examination reasoning. For a fixed, narrow application, task-specific training may be a better use of limited capacity. Here the objective is broader assistance, and no budget-matched specialist comparison is available. For this objective, concentrating all updates on a narrow task family could leave practical interaction formats underrepresented. Conversely, an undifferentiated concatenation would allow the largest datasets to determine the effective curriculum. We use explicit token quotas to make the intended balance reproducible and to prevent raw dataset size from determining every component's contribution.

\begin{figure*}[!t]
\centering\includegraphics[width=.9\textwidth]{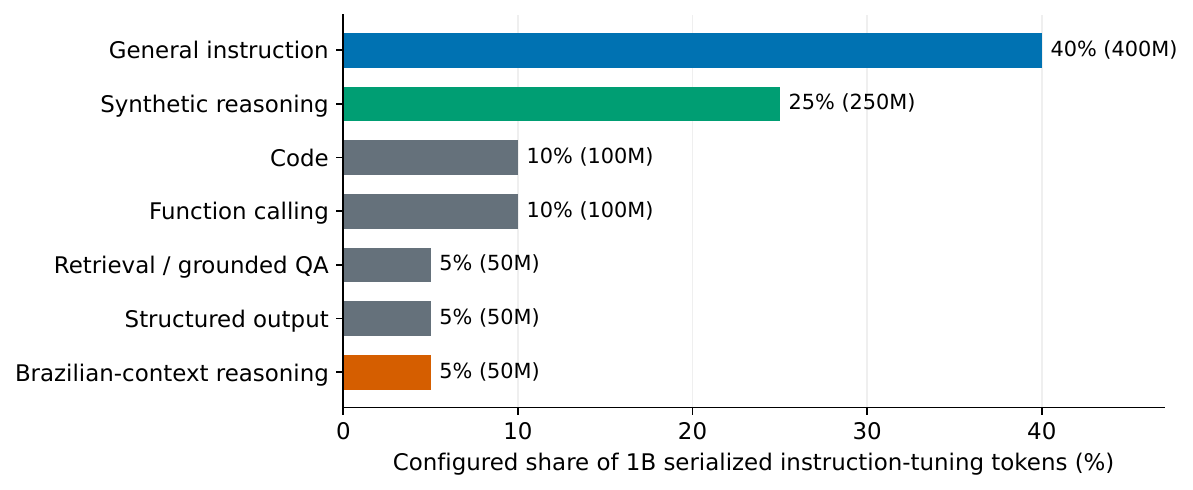}
\caption{Configured instruction-token allocation. The 400M/250M/100M/100M/50M/50M/50M quotas sum to 1B serialized tokens. Colors distinguish the general anchor, synthetic reasoning, application formats, and the Brazilian-context reasoning component; they do not encode measured importance.}
\label{fig:mixture}
\end{figure*}

Table~\ref{tab:mixture} and Figure~\ref{fig:mixture} describe the configured allocation of one billion serialized tokens. These are heuristic design choices, not weights selected through an optimization study. They express the desired balance between broad assistance, reasoning, and application-oriented behavior. The present experiments cannot identify an optimal allocation or establish which component causes any observed benchmark result.

\begin{table*}[!t]
\caption{Configured instruction-tuning mixture. Shares refer to serialized tokens, including prompts and special tokens, not numbers of examples or exclusively assistant-target tokens. ``Repeat'' indicates whether source recycling is permitted. Realized source counts are not independently available.}
\label{tab:mixture}
\centering\small\setlength{\tabcolsep}{5pt}
\begin{tabular}{llrrl}
\hline
Component & Source & Share & Tokens (M) & Repeat \\
\hline
General instruction & GigaVerbo-v2 general & 40\% & 400 & No \\
Synthetic reasoning & Reasoning-v1 Portuguese & 25\% & 250 & No \\
Code & GigaVerbo-v2 code & 10\% & 100 & Yes \\
Function calling & GigaVerbo-v2 function call & 10\% & 100 & Yes \\
Retrieval / grounded QA & GigaVerbo-v2 retrieval & 5\% & 50 & No \\
Structured output & GigaVerbo-v2 structured & 5\% & 50 & Yes \\
Brazilian-context reasoning & Bode reasoning (train) & 5\% & 50 & Yes \\
\hline
\end{tabular}

\end{table*}

\paragraph{General assistance.}
The largest component, 40\%, is the general GigaVerbo-v2-SFT subset. It supplies a broad instruction-following anchor so that specialized reasoning and application formats do not dominate the entire curriculum. Its purpose is to expose the model to varied requests, response styles, and Portuguese interaction patterns. The configured instruction-quality threshold is 3.5 on the dataset's reported score, which is model-assessed rather than a guarantee of human-verified correctness \cite{gigaverbosft}.

\paragraph{Reasoning breadth and Brazilian context.}
A 25\% allocation to \texttt{cnmoro/reasoning-v1-20m-portuguese} provides examples organized as prompt, thought, and answer \cite{reasoningpt}. The configuration caps source scanning at one million rows and does not simply consume the entire synthetic collection. A separate 5\% allocation to the training split of the \texttt{recogna-nlp/Bode-reasoning} dataset introduces reasoning grounded partly in Brazilian educational and legal examination contexts \cite{bode}. The intended complementarity is between synthetic breadth and locally recognizable problem formulations. Here Bode denotes the reasoning dataset used as training input, not an additional model initialization. Bode is not a pure Brazilian-culture corpus: it combines examination and synthetic reasoning sources. Its use also creates a direct need to investigate overlap with examination benchmarks.

\paragraph{Code and tool-oriented interaction.}
Code and function-calling examples each receive 10\%. Code is included as a structured problem-solving and technical-assistance capability. Function calling exposes the model to choosing actions and expressing arguments in machine-readable forms. These allocations aim to make a Portuguese assistant useful beyond free-form conversation. They do not establish that the final model can reliably execute tools: the present harness does not validate API selection, argument correctness, or interpretation of live tool results.

\paragraph{Grounding and output control.}
Retrieval-oriented and structured-output examples each receive 5\%. Retrieval examples provide training exposure to answering with supplied context, while structured-output examples emphasize adherence to requested formats such as JSON. Together, they target practical constraints of document-oriented assistance and software integration. Their smaller shares reserve capacity for broad language and reasoning while ensuring that these formats are not absent. Faithfulness and schema compliance nevertheless require separate measurements before deployment claims can be made.

\subsection{Instruction Formatting and Data Preparation}
\noindent The chat serialization derives from the Qwen3.5 template, with instruction and reasoning guidance in Brazilian Portuguese. The default system instruction identifies the model as Guará and asks it to respond clearly, directly, and naturally in Brazilian Portuguese. It also discourages invented tool results and sources. These are training instructions, not measured guarantees about reliability.

The reasoning component does not force every answer to include an explicit reasoning trace. For eligible reasoning examples, the preparation code uses a deterministic prompt-based choice with configured fraction 0.7; the remaining cases use direct answers. This is a fraction within applicable examples, not 70\% of all instruction-tuning tokens. The intended balance is to retain exposure to multi-step reasoning without making extended reasoning the required response to every simple request.

The preparation pipeline filters empty or oversized inputs, applies the configured quality threshold to GigaVerbo subsets, and deduplicates tokenized examples. Deduplication allows deliberate repetition in sources whose configurations explicitly permit it. Recycling is enabled for code, function calling, structured output, and Bode; it is disabled for general instructions, synthetic reasoning, and retrieval. Thus token quotas measure training exposure rather than unique information. The maximum serialized example size is 8,192 tokens, while training uses packed 1,024-token blocks; a block boundary need not coincide with the end of a conversation.

\section{\uppercase{Evaluation Protocol}}\label{sec:evaluation}
\subsection{Comparison Set and Coverage}
\noindent We analyze Guará 0.8B and five instruction-model comparators spanning nominal sizes from 0.5B to 1.7B. This is a restricted, retrospective comparison set, not an exhaustive ranking. Qwen3.5 0.8B Base is discussed only as Guará's initialization. The Portuguese run evaluates the local final SFT checkpoint

PoETa V2 is a Portuguese language-model evaluation suite that specifies datasets, prompts, demonstrations, and task-specific scoring across reasoning, knowledge, question answering, classification, and proverb interpretation. It is an evaluation framework rather than a single dataset or a single aggregate metric.

Table~\ref{tab:coverage} summarizes the completed execution. The Portuguese harness supplies all nine requested tasks, and the modified PoETa V2 execution supplies all 44 requested tasks for every selected model. Completion establishes coverage of this configured execution, not equivalence to the official PoETa protocol. Dataset substitutions, a repaired STS scoring rule, and remaining response-format limitations are documented below. Although the launcher marks the explicit task selection as a subset, comparison with the task manifest confirms all 44 configured tasks are present.

\begin{table}[t]
\caption{Available evidence for six models. Records count model--task result files. All requested tasks have saved results.}
\label{tab:coverage}\centering\small\setlength{\tabcolsep}{4pt}
\begin{tabular}{lrrr}
\hline
Suite & Requested & Available & Records \\
\hline
Portuguese harness & 9 & 9 & 54 \\
Modified PoETa V2 & 44 & 44 & 264 \\
\hline
\end{tabular}

\end{table}

The Portuguese harness contains 14,150 task cases per model (Table~\ref{tab:tasks}); modified PoETa adds 11,277. These are not counts of unique questions: tasks can share inputs within and across suites, notably ASSIN2 and examination variants. PoETa applies a 300-example cap to 39 tasks; actual sizes range from 51 to 636, with 80 TweetSentBR cases, 63 FaQuAD cases, and 60 code-description cases. The cap is not evidence of a representative sample. The combined analysis contains 318 result files and 53 task variants, not 53 independent datasets.

\begin{table}[t]
\caption{Portuguese-harness task cases after configured few-shot exclusions, demonstration counts, and primary metrics.}
\label{tab:tasks}\centering\small
\begin{tabular}{lrrl}
\hline
Task & Cases & Shots & Primary metric \\
\hline
ENEM & 1,429 & 3 & Accuracy \\
BLUEX & 719 & 3 & Accuracy \\
OAB & 2,195 & 3 & Accuracy \\
ASSIN2 RTE & 2,448 & 15 & Macro-F1 \\
ASSIN2 STS & 2,448 & 15 & Pearson $r$ \\
FaQuAD NLI & 650 & 15 & Macro-F1 \\
HateBR & 1,400 & 25 & Macro-F1 \\
PT hate speech & 851 & 25 & Macro-F1 \\
TweetSentBR & 2,010 & 25 & Macro-F1 \\
\hline
\end{tabular}

\end{table}

The Portuguese-harness primary metrics are accuracy for ENEM, BLUEX, and OAB; macro-F1 for classification tasks; and Pearson correlation for ASSIN2 STS. PoETa primary metrics follow its task manifest, with raw percentage-valued F1 and accuracy rescaled consistently for display. FaQuAD in PoETa is extractive QA scored by token F1, whereas the Portuguese-harness task is NLI scored by macro-F1. They are not pooled.

\subsection{Modified PoETa Data and Scoring}
\noindent The PoETa checkout is revision \texttt{653a9b14}. Its historical ENEM download is replaced by text-only Maritaca ENEM 2022--2024 questions \cite{maritacaenem}; ARC-Challenge uses \texttt{marlosb/ai2\_arc-pt} at a pinned revision. ARC-Easy uses the European Portuguese test JSON from Eurolingua/arcx \cite{arcx}, with a pinned revision and recorded file URL. This PT-PT translation is not a Brazilian Portuguese test set. Neither ARC replacement is verified as identical to the original benchmark translation. The combined ENEM task has 393 cases. A separate ENEM-2022 task retains 118 cases and its own selection logic, while using the modified parent task for demonstrations. These variants can overlap and must not be counted as independent evidence. The substituted parent pool includes 2022 questions; the artifacts do not establish that all ENEM-2022 demonstrations are disjoint from its test questions. This possible demonstration--test overlap is an evaluation-time leakage issue, distinct from training--benchmark contamination: a test question may appear in the prompt regardless of whether it was seen during training. It requires a separate item-level audit of the demonstrations supplied for each evaluated question. These substitutions prevent direct comparison to official PoETa scores. Full revisions and local compatibility-code hashes accompany the analysis.

We use \emph{modified PoETa} to denote our adaptation of PoETa V2, including replacement dataset sources for unavailable ENEM and ARC resources, a PT-PT ARC-Easy variant, task-specific sample caps, and the model-interface settings documented here. We use \emph{repaired runs} to denote evaluations performed after correcting premature stopping on leading whitespace and STS scoring. The latter preserves reference scores and assigns a fallback prediction of 1.0 to invalid numerical responses. Thus, the reported results are repaired runs of a modified benchmark, rather than a reproduction of the official PoETa leaderboard; these corrections do not eliminate dataset, prompting, or output-format limitations.

PoETa uses \texttt{dynamic-random} demonstrations, with task-specific shot counts in Table~\ref{tab:poeta}. Its greedy IMDB and SST-2 scorers require equality of the stripped, lowercased output and target label; additional text can therefore invalidate a semantically correct answer. ASSIN2 RTE similarly scores generated labels. Scores measure the combined behavior of the model, prompt, stopping rule, and parser, rather than knowledge alone.

The upstream ASSIN2 STS scorer changes the reference to 5.0 when parsing fails \cite{poetascoring}. The repaired run overrides this behavior for all six models: the reference remains unchanged, while a non-numeric or non-finite response receives a fallback prediction of 1.0 and is counted in \texttt{unknown\_pred}. Guará has 75.67\% invalid outputs, SmolLM2 30.67\%, and Tucano 100\%; the Qwen comparators record zero. Correlation and MSE therefore still reflect a consequential fallback convention. Tucano's constant predictions make Pearson correlation undefined; it is not imputed as zero. STS is tabulated and omitted from the unsigned heatmap and the separately stated 43-task descriptive win count.

\subsection{Inference and Artifact Audit}
\noindent Both runners record batch size one, greedy decoding, at most 256 generated tokens, seed 1234, BF16 inference, PyTorch 2.9.1+cu130, Transformers 5.12.0, Datasets 3.6.0, Hugging Face Hub 1.33.0, and NumPy 2.4.6. The Portuguese harness is revision \texttt{ab24923b}. Requested prompting uses native templates, Portuguese instructions, and disabled thinking where supported. For PoETa, the assembled few-shot context is wrapped as one user message. The local compatibility code folds the system instruction into the first user message for templates requiring strict user/assistant alternation.

The Portuguese harness records an active chat template for five selected models, but none for Tucano 1b1 Instruct. Tucano also uses a 2,048-token context, versus 4,096 for the others; three ENEM cases and one BLUEX case are marked as truncated, with six and one demonstrations removed. No truncation is recorded for other Portuguese-harness models. PoETa records zero cumulative overflow for Guará and the three Qwen comparators, one for SmolLM2, and 14 for Tucano. The first nonzero counts occur at causal judgment and persist in later records because the counter is cumulative; they are not additional overflows on every subsequent task. PoETa does not record the same effective-template diagnostics. These metadata are not interchangeable, and the near-zero Tucano PoETa scores warrant a template/output audit before model-level conclusions.

The analysis validates each result's job identity and suite revision, and checks every exported overall metric against its suite CSV. Sample counts match across models within every task. Dataset fingerprint records match where recorded: all nine Portuguese-harness tasks and 14 PoETa tasks. The other 30 PoETa tasks have empty fingerprint records; equality of empty records does not prove identical inputs. SHA-256 hashes preserve result and status provenance, and non-finite secondary metrics are retained as missing values with explicit flags.

One finalized execution per model and task supplies the reported scores; the repaired PoETa bundle also retains raw decoded generations and extracted answers. We therefore report descriptive differences, without paired significance tests or training-seed uncertainty. Standard errors exported by the harness remain in the supplementary data but do not justify paired comparisons. Small task sizes, output-format sensitivity, unverified equivalence of the local and Hub Guará artifacts, and dataset substitutions constrain interpretation. No benchmark or training was rerun for this analysis.

\section{\uppercase{Results}}\label{sec:results}
\subsection{Performance across Portuguese Tasks}
\noindent Table~\ref{tab:results} contains all 15 overall metrics exported for the nine Portuguese-harness tasks and six selected models. Guará 0.8B achieves the highest observed ENEM accuracy, OAB accuracy, and HateBR macro-F1 within this comparison set: 62.91\%, 45.56\%, and 83.47\%, respectively. The ENEM and OAB results are descriptive scores on benchmarks with documented training-source overlap risk, not evidence of improved reasoning on unseen examination questions (Section~\ref{sec:overlap}). The examination overlap does not itself establish contamination of HateBR, whose training--test separation also remains unverified.

\begin{table*}[!t]
\caption{Complete overall Portuguese-harness metrics for nine tasks and six models. Acc. and macro-F1 are multiplied by 100; $100r$ is signed Pearson correlation multiplied by 100. MSE is in original squared score units and lower is better ($\downarrow$); higher is better elsewhere. Bold marks the best value and underlining the second distinct best in each row, including ties, using unrounded values; neither implies significance. Q3.5 .8: Qwen 3.5 0.8B; Q2.5 .5/1.5: Qwen 2.5 0.5B Instruct / Qwen 2.5 1.5B Instruct; Smol 1.7: SmolLM 2 1.7B Instruct; Tucano: Tucano 1b1 Instruct.  $\ddagger$: documented overlap risk between Guará's configured training source and the examination collection; actual evaluated-item exposure and score inflation are unmeasured. Unmarked rows are not certified contamination-free. Exam-year breakdowns are not separate overall metrics.}
\label{tab:results}\centering\small\setlength{\tabcolsep}{4pt}
\begin{tabular}{llrrrrrr}
\hline
Task & Metric & Carcará 0.8 & Q3.5 .8 & Q2.5 .5 & Q2.5 1.5 & Smol 1.7 & Tucano \\
\hline
ENEM & Acc. & \textbf{62.91} & 38.21 & 36.88 & \underline{61.09} & 37.37 & 21.27 \\
BLUEX & Acc. & \underline{51.04} & 35.74 & 33.38 & \textbf{51.74} & 35.33 & 25.73 \\
OAB & Acc. & \textbf{45.56} & 24.51 & 36.54 & \underline{43.64} & 30.39 & 26.47 \\
ASSIN2 RTE & Macro-F1 & \underline{87.83} & 86.33 & 84.97 & \textbf{88.74} & 80.12 & 58.79 \\
ASSIN2 RTE & Acc. & \underline{87.91} & 86.40 & 84.97 & \textbf{88.81} & 80.19 & 62.01 \\
ASSIN2 STS & $100r$ & \underline{70.06} & 59.47 & 55.20 & \textbf{74.97} & 46.85 & 1.53 \\
ASSIN2 STS & MSE $\downarrow$ & 0.95 & \underline{0.89} & 1.29 & \textbf{0.51} & 1.06 & 1.01 \\
FaQuAD NLI & Macro-F1 & \underline{70.44} & 45.38 & 65.36 & \textbf{75.00} & 49.01 & 43.97 \\
FaQuAD NLI & Acc. & 78.15 & 45.69 & 71.69 & \textbf{80.62} & \underline{78.46} & \underline{78.46} \\
HateBR & Macro-F1 & \textbf{83.47} & \underline{79.02} & 48.16 & 75.73 & 63.85 & 32.66 \\
HateBR & Acc. & \textbf{83.50} & \underline{79.07} & 57.00 & 76.71 & 66.86 & 48.50 \\
PT hate speech & Macro-F1 & \underline{66.33} & 63.75 & 57.67 & \textbf{67.99} & 62.32 & 41.23 \\
PT hate speech & Acc. & \underline{71.80} & 65.10 & 67.69 & \textbf{72.27} & 68.63 & 70.15 \\
TweetSentBR & Macro-F1 & 45.79 & 51.46 & 41.95 & \textbf{60.61} & \underline{51.47} & 32.06 \\
TweetSentBR & Acc. & \underline{59.25} & 58.06 & 55.32 & \textbf{68.96} & 55.57 & 50.50 \\
\hline
\end{tabular}

\end{table*}

The model is competitive but not uniformly strongest. Qwen 2.5 1.5B Instruct has higher BLUEX accuracy (51.74 versus 51.04), ASSIN2 RTE macro-F1 (88.74 versus 87.83), STS correlation (0.7497 versus 0.7006), FaQuAD macro-F1 (75.00 versus 70.44), and Portuguese hate-speech macro-F1 (67.99 versus 66.33). Guará's strongest relative examination scores therefore coexist with a narrower semantic and classification profile than a claim of general superiority would suggest.

Sentiment is the clearest weakness. Guará 0.8B obtains TweetSentBR macro-F1 of 45.79, below Qwen 2.5 1.5B Instruct (60.61), SmolLM 2 1.7B Instruct (51.47), and Qwen 3.5 0.8B (51.46). Training on diverse Portuguese instructions and reasoning does not establish robust transfer to informal sentiment expression. Regional language, irony, and class-specific error patterns are possible follow-up topics, but the present aggregate results do not identify the cause of this gap.

\subsection{Same-Size Comparator and Compactness}
\noindent Guará exceeds Qwen 3.5 0.8B on eight of nine Portuguese-harness primary metrics, with ENEM and OAB accuracy differences of +24.70 and +21.05 percentage points. Because the configured Bode source contains questions from these examination collections, the ENEM and OAB gains cannot be attributed to improved reasoning or unseen-question generalization; the extent of actual exposure and its effect on the scores are unknown. TweetSentBR is the exception ($-5.67$ macro-F1 points). Guará has approximately 0.752B text parameters, versus 1.544B for Qwen2.5-1.5B and 1.711B for SmolLM2. Higher examination scores coexist with weaker sentiment performance. Supplementary figures show taskwise differences and size profiles; parameter counts are not measurements of latency or energy efficiency. The same-size comparison does not isolate a training-stage effect: Guará was initialized from the base checkpoint, not from the evaluated instruction model.

\subsection{Modified PoETa: Broader but Uneven Transfer}
\begin{figure*}[!t]
\centering\includegraphics[width=\textwidth]{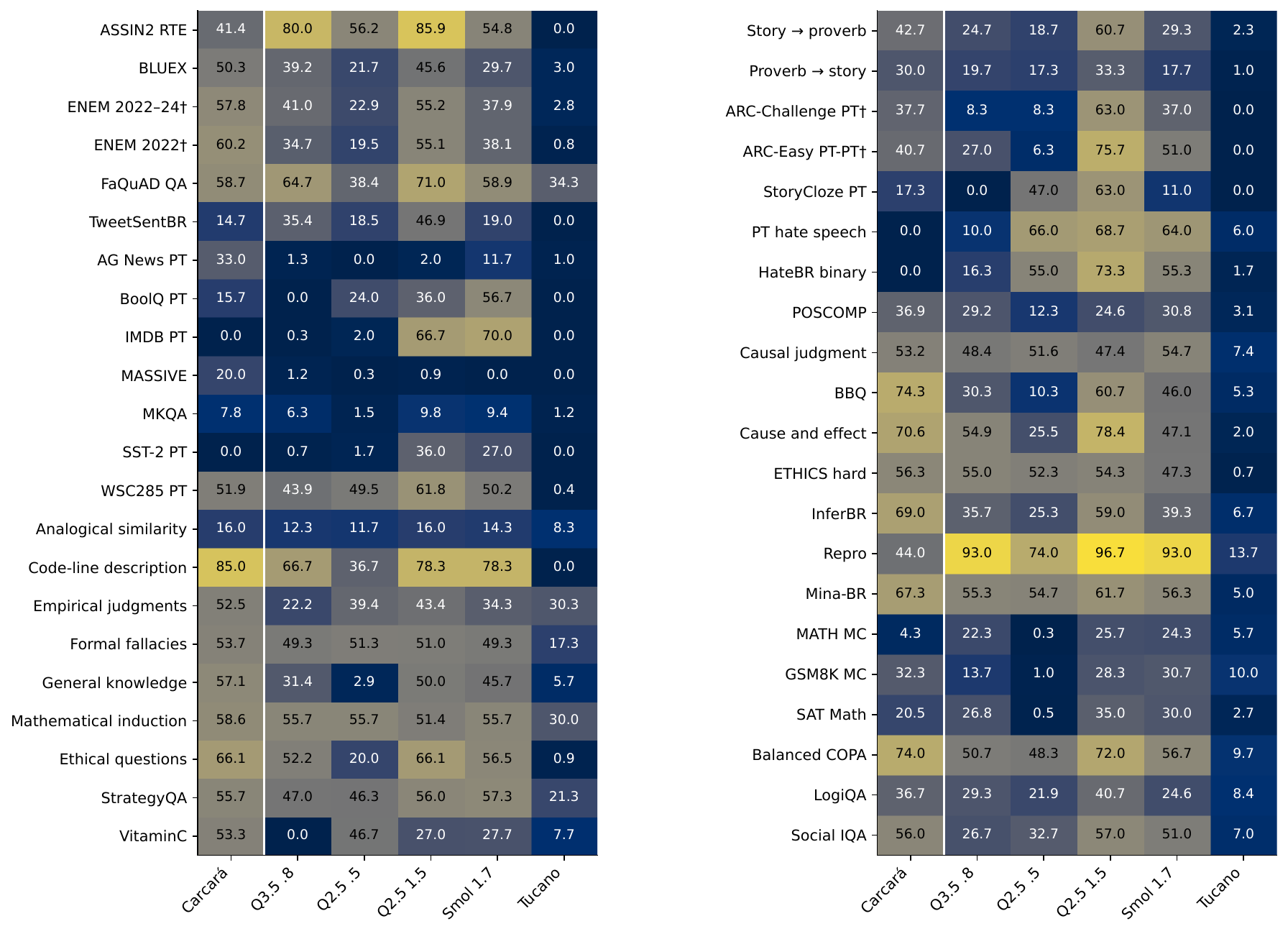}
\caption{Modified-PoETa task profiles from the repaired run for all six models. Color ranges from 0 (dark) to 100 (light); all primary scores are converted to that display scale without averaging. STS is omitted because its signed correlation is not on this unsigned display scale; it remains in the results tables. $\dagger$ marks a modified dataset or parent demonstration pool. ENEM and BLUEX additionally have documented Guará training-source overlap risk (Section~\ref{sec:overlap}); the $\dagger$ symbol denotes protocol modifications only. Low and zero scores are retained, including protocol-sensitive outcomes.}
\label{fig:poeta}
\end{figure*}

\noindent Tables~\ref{tab:poeta} and~\ref{tab:poeta2} report all 44 PoETa primary results, including the corrected STS row. Figure~\ref{fig:poeta} displays the other 43 task profiles. Guará exceeds Qwen 3.5 0.8B on 33 of these 43 outcomes and is below it on ten: RTE, FaQuAD QA, TweetSentBR, IMDB, SST-2, both hate-speech tasks, Repro, MATH, and SAT Math. These are descriptive counts rather than aggregate scores or significance claims. Across the six models, Guará has the highest or tied-highest observed value on 20 of the 43 tasks.

\begin{table*}[!t]
\caption{Modified-PoETa primary results, part 1 of 2 on a 0--100 display scale, except signed $100r$ in the STS row. Q3.5 .8, Q2.5 .5/1.5, Smol 1.7, and Tucano denote the same instruction comparators as Table~\ref{tab:results}. F1 means macro-F1 for classification, token F1 for FaQuAD, and the manifest's best-F1 for MKQA. Bold marks the best score and underlining the second distinct best in each row, including ties. Ranks use unrounded values and do not imply significance. $\dagger$: modified dataset or parent demonstration pool. $\ddagger$: documented training-source overlap risk for Guará; actual evaluated-item exposure is unmeasured, and unmarked rows are not certified contamination-free. $\ast$: reference-preserving STS scoring with invalid-output fallback prediction 1.0. ---: non-finite result. All six models use the repaired stopping and scoring protocol.}
\label{tab:poeta}\centering\scriptsize\setlength{\tabcolsep}{3pt}
\begin{tabular}{lrrlrrrrrr}
\hline
Task & $n$ & Shots & Metric & Carcará 0.8 & Q3.5 .8 & Q2.5 .5 & Q2.5 1.5 & Smol 1.7 & Tucano \\
\hline
ASSIN2 RTE & 300 & 18 & F1 & 41.38 & \underline{79.99} & 56.23 & \textbf{85.94} & 54.81 & 0.00 \\
ASSIN2 STS$\ast$ & 300 & 15 & $r^\ast$ & -21.73 & \underline{-1.22} & -1.56 & \textbf{35.29} & -5.05 & --- \\
BLUEX & 636 & 1 & Acc. & \textbf{50.31} & 39.15 & 21.70 & \underline{45.60} & 29.72 & 2.99 \\
ENEM 2022--24$\dagger$ & 393 & 1 & Acc. & \textbf{57.76} & 40.97 & 22.90 & \underline{55.22} & 37.91 & 2.80 \\
ENEM 2022$\dagger$ & 118 & 1 & Acc. & \textbf{60.17} & 34.75 & 19.49 & \underline{55.08} & 38.14 & 0.85 \\
FaQuAD QA & 63 & 4 & F1 & 58.72 & \underline{64.67} & 38.44 & \textbf{71.05} & 58.86 & 34.30 \\
TweetSentBR & 80 & 30 & F1 & 14.66 & \underline{35.38} & 18.52 & \textbf{46.89} & 19.05 & 0.00 \\
AG News PT & 300 & 12 & Acc. & \textbf{33.00} & 1.33 & 0.00 & 2.00 & \underline{11.67} & 1.00 \\
BoolQ PT & 300 & 4 & Acc. & 15.67 & 0.00 & 24.00 & \underline{36.00} & \textbf{56.67} & 0.00 \\
IMDB PT & 300 & 2 & Acc. & 0.00 & 0.33 & 2.00 & \underline{66.67} & \textbf{70.00} & 0.00 \\
MASSIVE & 300 & 36 & F1 & \textbf{19.96} & \underline{1.23} & 0.28 & 0.85 & 0.00 & 0.00 \\
MKQA & 300 & 40 & F1 & 7.83 & 6.35 & 1.53 & \textbf{9.84} & \underline{9.37} & 1.16 \\
SST-2 PT & 300 & 34 & Acc. & 0.00 & 0.67 & 1.67 & \textbf{36.00} & \underline{27.00} & 0.00 \\
WSC285 PT & 285 & 18 & Acc. & \underline{51.93} & 43.86 & 49.47 & \textbf{61.75} & 50.18 & 0.35 \\
Analogical similarity & 300 & 5 & Acc. & \textbf{16.00} & 12.33 & 11.67 & \textbf{16.00} & \underline{14.33} & 8.33 \\
Code-line description & 60 & 5 & Acc. & \textbf{85.00} & 66.67 & 36.67 & \underline{78.33} & \underline{78.33} & 0.00 \\
Empirical judgments & 99 & 5 & Acc. & \textbf{52.53} & 22.22 & 39.39 & \underline{43.43} & 34.34 & 30.30 \\
Formal fallacies & 300 & 5 & Acc. & \textbf{53.67} & 49.33 & \underline{51.33} & 51.00 & 49.33 & 17.33 \\
General knowledge & 70 & 5 & Acc. & \textbf{57.14} & 31.43 & 2.86 & \underline{50.00} & 45.71 & 5.71 \\
Mathematical induction & 70 & 5 & Acc. & \textbf{58.57} & \underline{55.71} & \underline{55.71} & 51.43 & \underline{55.71} & 30.00 \\
Ethical questions & 115 & 5 & Acc. & \textbf{66.09} & 52.17 & 20.00 & \textbf{66.09} & \underline{56.52} & 0.87 \\
StrategyQA & 300 & 5 & Acc. & 55.67 & 47.00 & 46.33 & \underline{56.00} & \textbf{57.33} & 21.33 \\
\hline
\end{tabular}

\end{table*}

\begin{table*}[!t]
\caption{Modified-PoETa primary results, part 2 of 2. All values use the repaired six-model run with corrected leading-whitespace stopping. Bold marks the best score and underlining the second distinct best in each row, including ties, using unrounded values; neither implies significance. All rows use accuracy multiplied by 100; notation and comparator definitions follow Table~\ref{tab:poeta}. ARC-Easy uses PT-PT data. Both zero hate-speech scores and low mathematical reasoning scores are retained.}
\label{tab:poeta2}\centering\scriptsize\setlength{\tabcolsep}{3pt}
\begin{tabular}{lrrlrrrrrr}
\hline
Task & $n$ & Shots & Metric & Carcará 0.8 & Q3.5 .8 & Q2.5 .5 & Q2.5 1.5 & Smol 1.7 & Tucano \\
\hline
VitaminC & 300 & 5 & Acc. & \textbf{53.33} & 0.00 & \underline{46.67} & 27.00 & 27.67 & 7.67 \\
Story $\to$ proverb & 300 & 5 & Acc. & \underline{42.67} & 24.67 & 18.67 & \textbf{60.67} & 29.33 & 2.33 \\
Proverb $\to$ story & 300 & 5 & Acc. & \underline{30.00} & 19.67 & 17.33 & \textbf{33.33} & 17.67 & 1.00 \\
ARC-Challenge PT$\dagger$ & 300 & 5 & Acc. & \underline{37.67} & 8.33 & 8.33 & \textbf{63.00} & 37.00 & 0.00 \\
ARC-Easy PT-PT$\dagger$ & 300 & 5 & Acc. & 40.67 & 27.00 & 6.33 & \textbf{75.67} & \underline{51.00} & 0.00 \\
StoryCloze PT & 300 & 5 & Acc. & 17.33 & 0.00 & \underline{47.00} & \textbf{63.00} & 11.00 & 0.00 \\
PT hate speech & 300 & 5 & Acc. & 0.00 & 10.00 & \underline{66.00} & \textbf{68.67} & 64.00 & 6.00 \\
HateBR binary & 300 & 5 & Acc. & 0.00 & 16.33 & 55.00 & \textbf{73.33} & \underline{55.33} & 1.67 \\
POSCOMP & 130 & 3 & Acc. & \textbf{36.92} & 29.23 & 12.31 & 24.62 & \underline{30.77} & 3.08 \\
Causal judgment & 190 & 5 & Acc. & \underline{53.16} & 48.42 & 51.58 & 47.37 & \textbf{54.74} & 7.37 \\
BBQ & 300 & 5 & Acc. & \textbf{74.33} & 30.33 & 10.33 & \underline{60.67} & 46.00 & 5.33 \\
Cause and effect & 51 & 5 & Acc. & \underline{70.59} & 54.90 & 25.49 & \textbf{78.43} & 47.06 & 1.96 \\
ETHICS hard & 300 & 5 & Acc. & \textbf{56.33} & \underline{55.00} & 52.33 & 54.33 & 47.33 & 0.67 \\
InferBR & 300 & 5 & Acc. & \textbf{69.00} & 35.67 & 25.33 & \underline{59.00} & 39.33 & 6.67 \\
Repro & 300 & 5 & Acc. & 44.00 & \underline{93.00} & 74.00 & \textbf{96.67} & \underline{93.00} & 13.67 \\
Mina-BR & 300 & 5 & Acc. & \textbf{67.33} & 55.33 & 54.67 & \underline{61.67} & 56.33 & 5.00 \\
MATH MC & 300 & 5 & Acc. & 4.33 & 22.33 & 0.33 & \textbf{25.67} & \underline{24.33} & 5.67 \\
GSM8K MC & 300 & 5 & Acc. & \textbf{32.33} & 13.67 & 1.00 & 28.33 & \underline{30.67} & 10.00 \\
SAT Math & 220 & 5 & Acc. & 20.45 & 26.82 & 0.45 & \textbf{35.00} & \underline{30.00} & 2.73 \\
Balanced COPA & 300 & 5 & Acc. & \textbf{74.00} & 50.67 & 48.33 & \underline{72.00} & 56.67 & 9.67 \\
LogiQA & 297 & 5 & Acc. & \underline{36.70} & 29.29 & 21.89 & \textbf{40.74} & 24.58 & 8.42 \\
Social IQA & 300 & 5 & Acc. & \underline{56.00} & 26.67 & 32.67 & \textbf{57.00} & 51.00 & 7.00 \\
\hline
\end{tabular}

\end{table*}

The modified-PoETa examination scores also have documented training-source overlap risk. Guará obtains 50.31\% BLUEX accuracy, 57.76\% on combined ENEM 2022--2024, and 60.17\% on the separate ENEM-2022 variant. Qwen 2.5 1.5B Instruct obtains 45.60\%, 55.22\%, and 55.08\%, respectively. These are different selections and prompting conditions from the Portuguese harness, not independent replications on uncontaminated examination material.

The additional tasks expose some intended capabilities more directly. Code-line description accuracy is 85.00\% on 60 examples, versus 78.33\% for both Qwen2.5-1.5B and SmolLM2; this is recognition of code descriptions, not executable coding evaluation. Guará obtains 37.67\% ARC-Challenge accuracy, below Qwen2.5-1.5B at 63.00\%. Its Broverbs story-to-proverb and proverb-to-story scores are 42.67\% and 30.00\%, above the same-size Qwen comparator's 24.67\% and 19.67\%, but below Qwen2.5-1.5B's 60.67\% and 33.33\%. These provide limited evidence about proverb interpretation, not general cultural competence.

Substantial weaknesses remain: Guará's modified-PoETa TweetSentBR macro-F1 is 14.66, compared with 35.38 for Qwen 3.5 0.8B and 46.89 for Qwen2.5-1.5B. IMDB and SST-2 exact-label accuracy are both zero, while SmolLM2 obtains 70.00\% and 27.00\%. BoolQ accuracy is 15.67\% and MKQA best-F1 is 7.83. Relative maxima such as MASSIVE F1 of 19.96 or AG News accuracy of 33.00 do not establish strong absolute task performance. These outcomes qualify any broad claim of instruction-following robustness.

The completed task set adds a more differentiated reasoning profile. Guará obtains 40.67\% ARC-Easy accuracy, compared with 75.67\% for Qwen2.5-1.5B, and 36.92\% POSCOMP accuracy on 130 examples, compared with 24.62\%. It reaches 69.00\% on InferBR and 67.33\% on Mina-BR, versus 59.00\% and 61.67\% for that comparator. Repro reverses this pattern: Guará scores 44.00\%, whereas Qwen 3.5 0.8B scores 93.00\% and Qwen2.5-1.5B scores 96.67\%. Including these Portuguese tasks does not establish uniform transfer across them.

Mathematical reasoning is also uneven. Guará obtains 32.33\% on GSM8K multiple choice, slightly above Qwen2.5-1.5B at 28.33\%, but only 4.33\% on MATH multiple choice and 20.45\% on SAT Math, below that comparator's 25.67\% and 35.00\%. These results do not establish reliable mathematical capability; likewise, BBQ accuracy of 74.33\% and ETHICS-hard accuracy of 56.33\% are task-specific answer scores, not fairness or safety guarantees; subgroup and response-level analyses are absent.

\subsection{Sensitivity across Evaluation Implementations}
\noindent Accuracy is the fraction of correctly classified examples. Macro-F1 averages class-specific F1 scores, giving each evaluated class equal weight; it can differ substantially from accuracy under class imbalance or out-of-label responses. For example, Guará's Portuguese-harness FaQuAD NLI accuracy is 78.15\%, but macro-F1 is 70.44. Likewise, Portuguese hate-speech accuracy is 71.80\% versus macro-F1 of 66.33. These are different summaries of the same predictions, not conflicting results.

Pearson $r$ measures linear association between predicted and reference similarity scores; it can be negative and is not an accuracy. MSE measures squared numerical error and is minimized. A predictor can preserve score ordering while having systematic calibration errors, so correlation and MSE need not rank models identically. Table~\ref{tab:results} retains raw MSE units while displaying correlation as $100r$.

Cross-suite comparisons additionally require matching the task formulation. Portuguese-harness FaQuAD is an NLI classification task, whereas PoETa FaQuAD evaluates extracted answers on 63 cases using exact match and token-overlap F1. Guará's 70.44 macro-F1 and 58.72 token F1 therefore measure different targets and cannot be interpreted as a performance drop. ENEM pools also differ: the Portuguese harness evaluates 1,429 cases across multiple exam years, while modified PoETa uses 393 text-only 2022--2024 cases and a separate 118-case 2022 variant. BLUEX sample sizes and question selections differ as well. OAB has no corresponding task in this PoETa run.

\begin{figure*}[!t]
\centering\includegraphics[width=.94\textwidth]{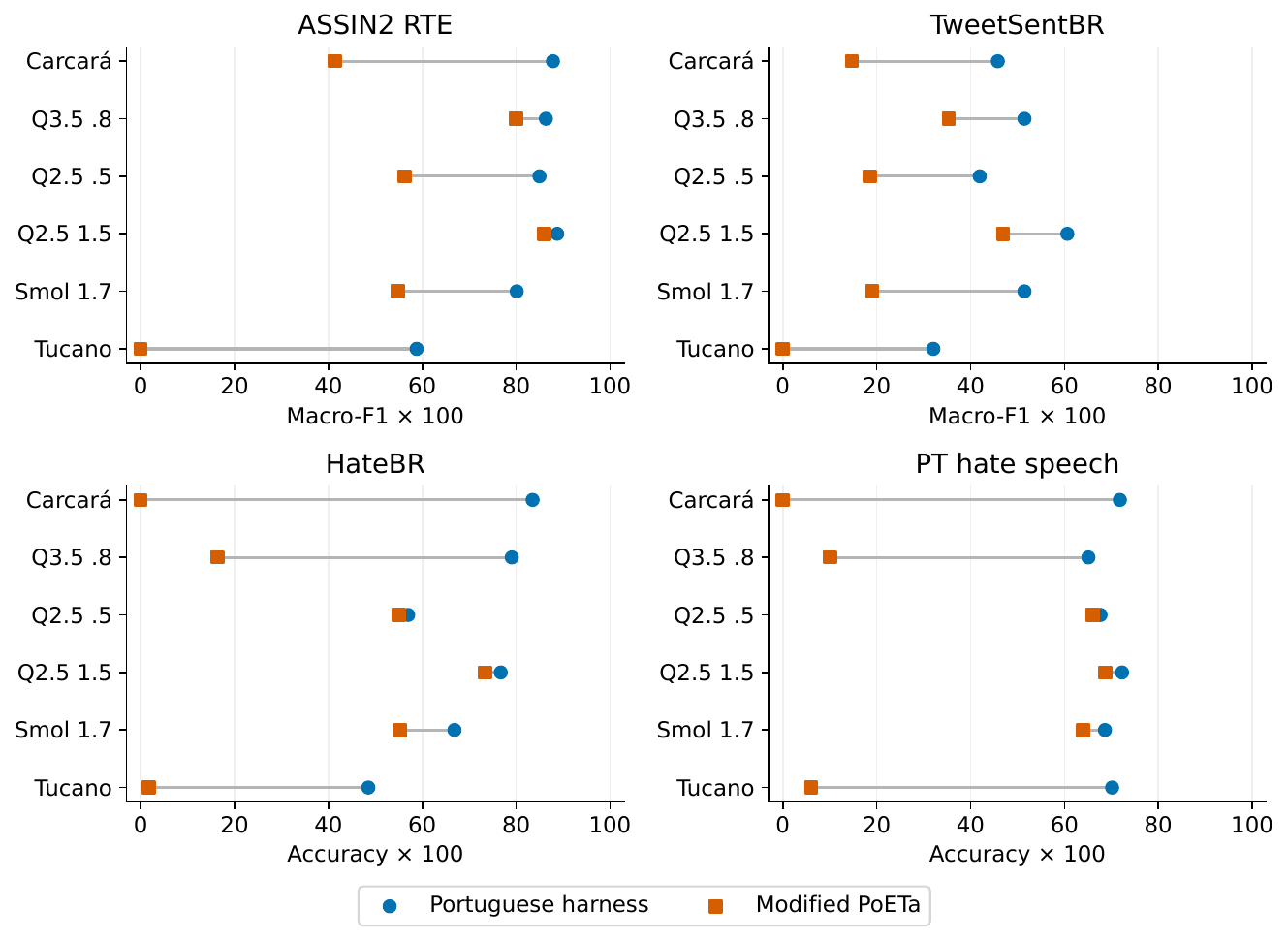}
\caption{Related classification outcomes under two implementations. Blue circles: Portuguese harness; orange squares: modified PoETa. Connecting lines show differing reported outcomes, not paired examples or causal effects. The upper panels use macro-F1 and lower panels accuracy, each multiplied by 100. Sample selections and prompting differ; outcomes are not pooled.}
\label{fig:protocol}
\end{figure*}

For shared classification tasks, metric identity is necessary but insufficient. Both ASSIN2 RTE reports use macro-F1; both TweetSentBR reports also use macro-F1. Their differences are not explained by switching to accuracy. Conversely, the primary Portuguese-harness hate-speech rows use macro-F1 and the primary PoETa rows use accuracy; Figure~\ref{fig:protocol} deliberately uses accuracy on both sides for those tasks. Prompt wording, few-shot demonstrations, test subsets, chat formatting, and output-label extraction still differ. Raw metric units are normalized only for display: PoETa RTE F1 is already on a 0--100 scale, whereas the Portuguese export is on 0--1. The plotting code uses each task's declared scale, avoiding a second multiplication by 100.

For ASSIN2 RTE specifically, the saved Portuguese-harness configuration uses 15 demonstrations selected by a fixed ID list, evaluates 2,448 cases, and presents explicitly labeled premise and hypothesis fields. PoETa uses 18 demonstrations in its dynamic-random mode, evaluates 300 cases, and phrases the pair as a question asking whether the hypothesis is true given the premise. Generation stops also differ: the Portuguese configuration uses a double newline, whereas PoETa stops at a single newline. The Portuguese pipeline applies its \texttt{find\_similar\_label} filter over \emph{Sim/Não}; PoETa instead strips surrounding whitespace, lowercases the entire answer, and uses that string as the predicted label. Thus an answer such as \emph{Sim, porque...} is not the label \emph{sim} under PoETa's scorer. These are verified implementation differences, not a demonstrated attribution of the score gap to any one factor. Isolating their effects requires identical evaluation examples and controlled changes to prompting, stopping, and label extraction, with response-level inspection. The present results do not establish how much of the gap reflects sampling, answer format, or inference errors.

\noindent Figure~\ref{fig:protocol} contrasts related classification tasks without treating their examples as paired observations. Guará's ASSIN2 RTE macro-F1 changes from 87.83 in the Portuguese harness to 41.38 in PoETa; TweetSentBR changes from 45.79 to 14.66. The sample counts differ (2,448 versus 300 for RTE; 2,010 versus 80 for TweetSentBR), as do prompts, demonstrations, and scoring. We therefore cannot attribute these gaps to a single parser or attribute a performance decrease to model capability alone; local/Hub artifact equivalence is also unverified.

The added hate-speech tasks make protocol dependence especially visible. Guará has Portuguese-harness accuracy of 83.50\% on HateBR and 71.80\% on Portuguese hate speech, yet zero accuracy on both PoETa versions, each containing 300 examples. The pinned PoETa scorers accept exact labels or the first match of the Portuguese labels \emph{inofensiva/ofensiva}; thus these are not simply the exact-match-only rules used for IMDB and SST-2. Processed predictions alone cannot fully separate label-format incompatibility, stopping behavior, and substantive errors. The HateBR strength in the Portuguese harness must not be generalized across protocols.

The STS discrepancy remains substantial after fixing reference mutation. The Portuguese harness reports $r=0.7006$ and MSE 0.95; repaired PoETa reports $r=-0.2173$ and MSE 6.54, with invalid numeric outputs in 227 of 300 cases. These scores use the unchanged reference labels but are strongly affected by the fallback prediction of 1.0. They do not establish that the model reverses semantic similarity judgments when given a matched numerical-answer protocol.

All six PoETa models ignore leading whitespace before matching text stop sequences, and raw decoded generations are retained alongside extracted answers. Across 11,277 cases per model, the five non-Tucano models have no empty extracted answers; Tucano retains 216 (1.92\%). Nonempty output is not synonymous with valid format or correctness: Tucano still has zero accuracy on both ARC tasks and 100\% invalid STS responses. The earlier Tucano-only and original runs are superseded in the displayed PoETa results. No model-specific repair is applied after scoring.

\section{\uppercase{Discussion}}\label{sec:discussion}
\subsection{A Brazilian-Context Model, Not a Single-Task Specialist}
\noindent The data mixture embodies a practical view of Brazilian-context assistance: broad Portuguese interaction should be combined with locally relevant reasoning and application formats. General instructions anchor conversational coverage; synthetic reasoning broadens problem structures; Bode introduces recognizable Brazilian examination contexts; and code, tools, retrieval, and structured output represent possible integration needs. These are complementary training intentions rather than capabilities automatically established by dataset inclusion.

The examination profile motivates investigation of educational assistance, including supervised practice and explanation of examination questions. Demonstrating educational benefit would require unseen questions, expert assessment of explanations, and learner-centered evaluation; the present overlap risks prevent such a conclusion.

The observed examination and HateBR results are consistent with a useful Portuguese task profile, but the evaluation only partially covers the proposed application space. Neither tool execution nor grounded document assistance is directly tested. Similarly, Brazilian context encompasses dialects, regional knowledge, social variation, and institutional interactions beyond ENEM and OAB. The added proverb and code-description probes broaden the evidence, but do not validate regional coverage, executable coding, or professional expertise. The contribution is a compact model, an explicit adaptation recipe, and a bounded empirical profile.

The mixture weights should also be understood as hypotheses about capacity allocation. The 40\% general component is intended to prevent over-specialization, while the separate reasoning and application quotas prevent larger sources from overwhelming smaller ones. There is no mixture ablation to establish that 40/25/10/10/5/5/5 is preferable to alternatives. Source-level evaluations, budget-matched mixtures, and dedicated sentiment data would help test whether the model's weaker areas follow from coverage, optimization, or response-format behavior.

\subsection{Training--Evaluation Overlap}\label{sec:overlap}
\noindent We audited public dataset cards, repository previews, and papers on 3 November 2026, without downloading datasets or models. This establishes provenance risks, not a measured contamination rate: the supplied artifacts do not identify every example consumed during training. The supplementary public-source audit records evidence and unresolved questions separately. The supplied configuration does not pin the SFT source revisions, and neither the actual consumed-example manifest nor realized source counts are available. Consequently, current public source contents cannot reconstruct checkpoint-specific exposure after filtering, sampling, packing, and repetition.

The strongest evidence concerns Bode. Its paper reports 1,263 ENEM, 605 BLUEX, and 2,001 OAB training examples \cite{bodereasoningpaper}, and its card identifies the examination repositories used by Portuguese evaluations \cite{bode}. A concrete public-preview match links Bode training ID \texttt{oab\_2010-01\_1} to benchmark ID \texttt{2010-01\_1}, with the same question \cite{bode,oabcard}. This confirms a duplicate across public source pools, not that this item survived our training filters or the benchmark's few-shot exclusions. Bode's own year-based holdouts (2023 for ENEM/BLUEX; 2018 for OAB) do not establish disjointness from an external benchmark containing other years. In particular, its declared ENEM training years include 2022, also present in our modified-PoETa evaluation.

The configured 5\% Bode component corresponds to a budget of 50 million serialized tokens and permits repetition; the held-out-file list is empty. This token share is not a fraction of contaminated benchmark items, and repetition may increase exposure to a matching question if it enters training. Neither the budget nor the empty held-out-file list alone establishes which evaluated questions were consumed. Therefore ENEM, BLUEX, and OAB outcomes have a documented source-overlap risk; neither the number of contaminated evaluated items nor score inflation can be estimated here. Publisher training counts are not Guará exposure counts. Added reasoning traces and quality filtering do not establish question-level separation.

For the remaining sources, the reviewed documentation does not establish benchmark separation. Aurora describes corpus deduplication \cite{aurora}; this is not evidence of benchmark exclusion from our selected shard. The Tucano~2 report describes benchmark decontamination for GigaVerbo-v2-Synth, whereas its SFT construction is documented separately \cite{tucano2}; that guarantee cannot be transferred to the selected GigaVerbo-v2-SFT subsets. The translated reasoning source and parent model documentation likewise provide insufficient evidence to certify separation for this experiment \cite{reasoningpt,qwen35}. These are unresolved risks, not confirmed additional leaks. Absence of a documented match does not certify the other benchmarks as contamination-free; conversely, the examination-source evidence does not establish contamination of every reported task.

Accordingly, examination results describe observed performance, not demonstrated generalization to unseen questions. Common evaluation fingerprints do not resolve training exposure, including exposure inherited by comparator models. Such inherited exposure cannot be assumed equal across models or used to dismiss the additional, documented Bode exposure route for Guará. A subsequent audit should pin source revisions and match identifiers, normalized question and option text, near-duplicates, and translated variants against the actual consumed training manifest. It should report overlap counts and denominators by task and training stage, distinguish matched from unverified items, and evaluate a verified disjoint subset with uncertainty estimates. A budget-matched no-Bode ablation would help assess the component's contribution, but would not certify separation from the remaining sources or inherited pretraining. We retain the measured scores without speculative corrections.

\subsection{Reproducibility, Scope, and Responsible Use}
\noindent The available configuration documents the 50M-token CPT allocation and instruction mixture, while the final checkpoint independently records the completed 1B serialized instruction budget. Source-level realized counts and a standalone CPT completion record are still missing. Model parameter counts and evaluation settings are recorded, but hardware-normalized training and inference profiles are not. These gaps constrain claims about both exact reproducibility and efficiency.

The instruction-only comparison set is intentionally limited. It excludes larger systems and should not be described as a global leaderboard. Effective template and context differences, especially for Tucano 1b1 Instruct, also constrain cross-model interpretations. Saved processed PoETa predictions permit output-format diagnostics; the repaired run records raw decoded generations, extracted answers, and finalized metadata for all six models. The two implementations now provide complementary evidence, but their divergent outcomes make response-level validation more urgent. Additional runs should save responses, audit templates and parsers, validate demonstration/test separation, and include repeated seeds. For STS, references are now preserved, but a numerical-output protocol and explicit invalid-answer reporting remain necessary to reduce dependence on fallback predictions.

Aurora-PT is distributed under CC-BY-NC-SA 4.0 and describes a research-oriented, non-commercial scope \cite{aurora}. The model's source-data obligations must be considered separately from the parent checkpoint's license; this paper does not assign a new blanket license to the adapted weights. Educational and legal benchmark results are not sufficient evidence for autonomous professional advice or safety-critical use. Practical deployment would require domain-specific assessment, privacy controls, and human oversight appropriate to the application.

\section{\uppercase{Future Work}}\label{sec:future}
\noindent The priority is a controlled evaluation of continued pretraining. We propose comparing the unchanged base model, the CPT checkpoint, instruction tuning directly from the base, and CPT followed by the same instruction tuning. Fixed instruction data, evaluation examples, decoding settings, and repeated seeds would help isolate the added value of CPT; a compute-matched comparison should also test whether its budget is better spent on instruction tuning. Portuguese held-out language-model loss and downstream task performance should both be reported.

Budget-matched specialist and mixed-data models should test the capacity-allocation rationale, alongside mixture ablations and source-level exposure accounting. Evaluation should remove exact and near-duplicate training questions, verify local and released checkpoint equivalence, and control prompts and answer extraction. Additional studies should assess regional and cultural coverage, educational explanations, tool execution, retrieval faithfulness, and structured-output validity. Hardware profiling should record peak GPU memory, throughput, and separate preparation, CPT, instruction-tuning, and evaluation times.



\section{\uppercase{Conclusion}}
\noindent Guará 0.8B is a compact language model for Brazilian-context research, developed through Portuguese continued pretraining and instruction tuning of Qwen3.5 0.8B Base. Its recipe combines a bounded Aurora adaptation stage with a deliberately mixed instruction budget covering general assistance, reasoning, application formats, and Brazilian-context reasoning. The completed model contains approximately 752 million text parameters and has consumed one billion serialized instruction-tuning tokens.

Across six selected instruction models, the Portuguese harness shows favorable ENEM, OAB, and HateBR results; documented examination-source overlap prevents interpreting the exam scores as uncontaminated generalization. The 44 modified-PoETa tasks add evidence on examinations, code descriptions, and proverbs, but expose severe mathematical and classification limitations. The 318-artifact audit confirms completed task coverage under shared repaired PoETa stopping and reference-preserving STS scoring. Thus the evidence supports a task-dependent compact-model profile, not general superiority or an official PoETa ranking. Stopping, answer formatting, and the unverified local-to-Hub artifact equivalence constrain cross-suite interpretation. Contamination-controlled evaluation, mixture ablations, corrected output-level scoring, and repeated evaluations are the next steps toward establishing how reliably this Brazilian-context design transfers beyond its training distribution.

\section*{\uppercase{Acknowledgements}}
The authors are grateful to the Eldorado Research Institute.

\bibliographystyle{apalike}
\bibliography{references}
\end{document}